\pdfoutput=1
\documentclass[letterpaper, 10 pt, journal, twoside]{IEEEtran}

\usepackage{cite}
\usepackage{amsmath,amssymb}
\usepackage{graphicx}
\usepackage{booktabs}
\usepackage{algorithm}
\usepackage[noend]{algpseudocode}
\usepackage{url}
\usepackage[hidelinks]{hyperref}

\newcommand{\dgr}{^\circ}
\newcommand{\vect}[1]{\mathbf{#1}}
\newcommand{\Log}{\operatorname{Log}}
\newcommand{\Exp}{\operatorname{Exp}}
\newcommand{\arw}{$\dgr/\sqrt{\mathrm{h}}$}
\newcommand{\nTest}{37}
\newcommand{\kmTest}{161}
\newcommand{\nOdy}{26}
\newcommand{\nMr}{8}
\newcommand{\nBor}{2}
\newcommand{\nNtu}{1}
\newcommand{\kmOdy}{90}
\newcommand{\arwOdy}{0.07}
\newcommand{\sbOdy}{0.12}
\newcommand{\kmMr}{47}
\newcommand{\arwMr}{0.62}
\newcommand{\sbMr}{2.1}
\newcommand{\kmBor}{20}
\newcommand{\arwBor}{0.16}
\newcommand{\sbBor}{0.26}
\newcommand{\kmNtu}{4}
\newcommand{\arwNtu}{0.76}
\newcommand{\sbNtu}{3.4}
\newcommand{\flN}{37}
\newcommand{\flAlO}{11.1}
\newcommand{\flAlC}{0.56}
\newcommand{\flAcO}{81.4}
\newcommand{\flAcC}{1.36}
\newcommand{\flAcF}{60}
\newcommand{\flWorseMax}{0.04}
\newcommand{\lsAcO}{68.5}
\newcommand{\lsAcC}{3.05}
\newcommand{\lsAcF}{22}
\newcommand{\kiAcC}{2.37}
\newcommand{\kiAcF}{45}
\newcommand{\gzAcC}{1.89}
\newcommand{\gzAcF}{69}
\newcommand{\abDeltaAc}{14.5}
\newcommand{\abNoVelAc}{23.3}
\newcommand{\abMahonyAc}{39.9}
\newcommand{\abBoxAc}{1.56}
\newcommand{\abWideAc}{1.70}
\newcommand{\abExactAc}{1.99}
\newcommand{\flOrigMr}{23.5}
\newcommand{\flAnchorMr}{23.2}
\newcommand{\flStartMr}{2.48}
\newcommand{\flFullMr}{2.48}
\newcommand{\flNoDeltaMr}{30.2}
\newcommand{\flOrigNtu}{18.5}
\newcommand{\flAnchorNtu}{37.9}
\newcommand{\flStartNtu}{2.76}
\newcommand{\flStartOdy}{2.28}
\newcommand{\flFullOdy}{0.88}
\newcommand{\flStartBor}{4.56}
\newcommand{\flFullBor}{2.45}
\newcommand{\senLFiveMrAc}{2.7}
\newcommand{\hwEndO}{1009}
\newcommand{\hwAlO}{67.6}
\newcommand{\hwAcO}{615}
\newcommand{\flHoO}{6.98}
\newcommand{\flHoD}{6.26}
\newcommand{\flNOne}{20}
\newcommand{\flEMax}{4.34}
\newcommand{\flSlMed}{0.01}
\newcommand{\flSlMax}{0.05}
\newcommand{\flSlN}{19}
\newcommand{\lsHoO}{8.98}
\newcommand{\lsHoD}{9.13}
\newcommand{\kiHoO}{11.4}
\newcommand{\kiHoD}{13.4}
\newcommand{\gzHoO}{18.9}
\newcommand{\gzHoD}{15.1}
\newcommand{\lsHwThreeHD}{61.3}
\newcommand{\lsHwThreeHC}{72.1}
\newcommand{\lsHwThreeC}{26.0}
\newcommand{\kiHwThreeC}{14.5}
\newcommand{\lsRestC}{2.41}
\newcommand{\lsabWide}{3.69}
\newcommand{\flSegOL}{1.18}
\newcommand{\flSegDS}{0.07}
\newcommand{\lsSegDL}{0.52}
\newcommand{\segMaxC}{0.2}
\newcommand{\lagV}{17}
\newcommand{\lagRhoO}{1.8}
\newcommand{\lagTiltO}{0.49}
\newcommand{\lagCostO}{8.5}
\newcommand{\lagRhoD}{0.4}
\newcommand{\lagTiltD}{0.10}
\newcommand{\lagCostD}{1.7}
\newcommand{\lagPreLo}{15}
\newcommand{\lagPreHi}{16}
\newcommand{\lagObsLo}{13}
\newcommand{\lagObsHi}{19}
\newcommand{\lagTiltG}{0.02}
\newcommand{\hwDriftLo}{0.3}
\newcommand{\hwDriftHi}{0.4}
\newcommand{\drflOdy}{$2.0$}
\newcommand{\deflOdy}{$0.065$}
\newcommand{\drlsOdy}{$0.8$}
\newcommand{\drkiOdy}{$3.1$}
\newcommand{\drgzOdy}{$3.5$}
\newcommand{\degzOdy}{$0.135$}
\newcommand{\drMax}{0.04}
\newcommand{\slLo}{3}
\newcommand{\slHi}{31}
\newcommand{\lvDiffBor}{0.003}
\newcommand{\lvDiffOdy}{0.01}
\newcommand{\ofMrSd}{0.04}
\newcommand{\ofMrLo}{0.51}
\newcommand{\ofMrLatSd}{0.07}
\newcommand{\ofMrSig}{0.07}
\newcommand{\ofMrHi}{0.62}
\newcommand{\ofMrCost}{0.6}
\newcommand{\hwThreeShort}{50}
\newcommand{\ofLFive}{0.13}
\newcommand{\ofOneSdA}{1.5}
\newcommand{\ofOneSdB}{0.2}
\newcommand{\ofOneDev}{0.20}
\newcommand{\ofOdyRms}{0.02}
\newcommand{\ofBorRms}{0.06}
\newcommand{\ofBorErr}{0.02}
\newcommand{\rbkiDA}{16.5}
\newcommand{\rbkiDB}{12.5}
\newcommand{\rbkiCA}{2.51}
\newcommand{\rbkiCB}{2.26}
\newcommand{\rbgzDA}{5.84}
\newcommand{\rbgzDB}{11.9}
\newcommand{\rbgzCA}{1.25}
\newcommand{\rbgzCB}{1.53}
\newcommand{\gykiOff}{1.77}
\newcommand{\gykiOn}{2.23}
\newcommand{\hChange}{2}
\newcommand{\lsDelN}{36}
\newcommand{\lsDelW}{11}
\newcommand{\lsDelO}{20.6}
\newcommand{\lsDelD}{85.8}
\newcommand{\lsDelC}{6.24}
\newcommand{\odyTilt}{0.32}
\newcommand{\gykiNtuOff}{5.85}
\newcommand{\gykiNtuOn}{3.32}
\newcommand{\gzGarO}{0.21}
\newcommand{\gzGarC}{0.34}
\newcommand{\longO}{394}
\newcommand{\longC}{2.46}
\newcommand{\winN}{nine}
\newcommand{\winUni}{0.06}
\newcommand{\winTrap}{0.02}
\newcommand{\winKiss}{0.5}
\newcommand{\tauGainLo}{9}
\newcommand{\tauGainHi}{28}
\newcommand{\tauLossLo}{14}
\newcommand{\tauLossHi}{60}
\newcommand{\senLTwentyMax}{48}
\newcommand{\minF}{22}
\newcommand{\maxF}{69}

\newcommand{\fitcol}[1]{\resizebox{\ifdim\width>\columnwidth\columnwidth\else\width\fi}{!}{#1}}
\newcommand{\fittext}[1]{\resizebox{\ifdim\width>\textwidth\textwidth\else\width\fi}{!}{#1}}

\begin{document}

\title{Gravity-Anchored Tilt Correction:\\A Plug-in Layer that Suppresses Height Drift\\in LiDAR-Inertial Odometry}

\author{Lingtong Zhong, Binbin Li, and Guoqing Chen%
\thanks{(\emph{Corresponding author: Lingtong Zhong.})}%
\thanks{The authors are with Southeast University, Nanjing, China (e-mail: {\tt\footnotesize 230228946@seu.edu.cn}).}%
}

\markboth{Preprint}{Zhong \MakeLowercase{\textit{et al.}}: Gravity-Anchored Tilt Correction}

\maketitle
\suppressfloats[t] 

\begin{figure}[t]
\centering
\includegraphics[width=\columnwidth]{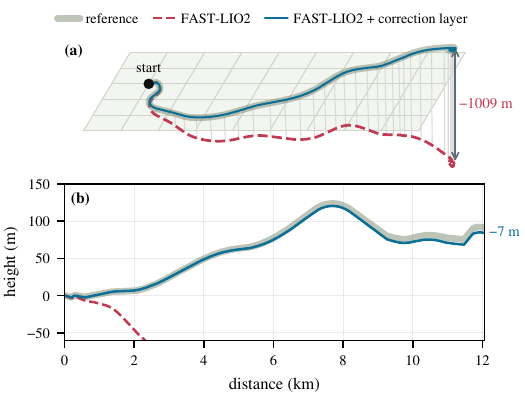}
\caption{A 12\,km highway drive (Highway1 of the Odyssey dataset) with FAST-LIO2, without and with the proposed correction layer. All trajectories start at the same pose and are not aligned afterwards. (a) Oblique view over a 1\,km ground grid, heights exaggerated three times. (b) Height along the route. The numbers give the error at the end of the drive.}
\label{fig:teaser}
\end{figure}

\begin{abstract}
Height is the weakest coordinate of LiDAR-inertial odometry on the road.
The estimated trajectory slowly tilts away from the horizontal, the map preserves the tilt, and after a few kilometres the height is wrong by tens of metres.
The inertial sensor inside the estimator does not prevent this, because a tilted map and a biased accelerometer explain the same measurements.
The earlier work LEVEL removes the systematic part of the tilt with a constant correction of the scans; this paper continues it, extends it to the use of an inertial sensor, and removes the part that no constant can.
To this end, the missing reference is restored outside the estimator.
A correction layer attached to the output of an unmodified odometry measures the direction of gravity from the accelerometer and from the velocity of the odometry itself over ten seconds, and turns the trajectory back towards it by a small fraction at every scan.
The two errors that would corrupt this reference, the accelerometer offset and the error of the vertical at the start, are estimated online; they become distinguishable from a tilt of the odometry when the vehicle turns.
A low-noise gyroscope, where available, reduces the lag of the correction.
On \nTest{} drives (\kmTest\,km) from four public datasets with four different inertial sensors, the layer reduces the height error that FAST-LIO2 accumulates from the start of a drive from \flAcO{} to \flAcC\,m on average, and the error that remains after alignment of the whole trajectory from \flAlO{} to \flAlC\,m, without affecting the horizontal accuracy.
With the same parameters it reduces the accumulated height error of LIO-SAM and of the LiDAR-only systems KISS-ICP and GenZ-ICP by factors of \lsAcF, \kiAcF{} and \gzAcF.
\end{abstract}


\begin{figure*}[t]
\centering
\includegraphics[width=\textwidth]{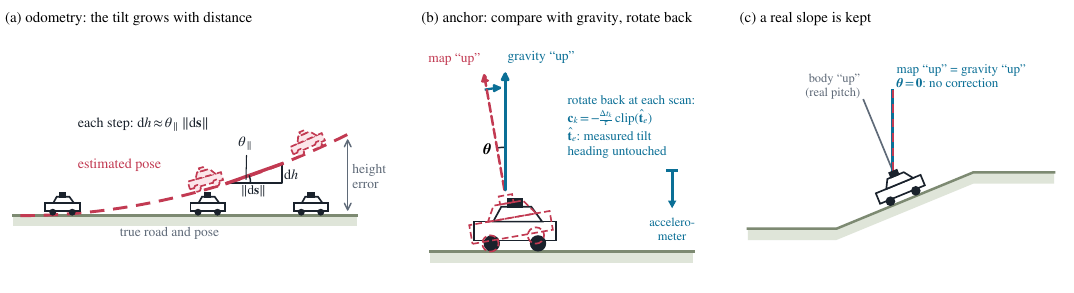}
\caption{The idea. Solid cars show the true pose, dashed red cars the pose estimated by the odometry. (a) The tilt of the odometry grows slowly with distance, and every step $\mathrm{d}\vect{s}$ adds $\mathrm{d}h$ to the height error. (b) The gravity anchor compares the vertical of the estimated map with the measured direction of gravity and turns the output back by a small fraction of the difference at every scan, without touching the heading. (c) On a real slope the vehicle pitches, but the vertical of the map and gravity still coincide, and nothing is corrected. Angles are exaggerated.}
\label{fig:concept}
\end{figure*}

\section{Introduction}
\label{sec:intro}

\IEEEPARstart{L}{iDAR} odometry estimates the motion of a vehicle by registering each scan to a map built from earlier scans \cite{zhang2014loam, vizzo2023kiss}; LiDAR-inertial odometry adds an inertial measurement unit (IMU) that predicts the motion in between \cite{xu2022fastlio2, shan2020liosam}.
On the road, the weakest coordinate of both is the height.
Buildings, poles and vegetation surround the vehicle and tie its horizontal position to the map, whereas the height and the two tilt angles rest almost entirely on the road surface, a nearly flat strip that looks alike from one scan to the next.
A pitch error of only $0.1\dgr$ costs 1.7\,m of height per kilometre, and since every scan is registered to the map, a tilt that has entered the map is passed on to all later poses.
Fig.~\ref{fig:teaser} shows what this means in practice: at the end of a 12\,km highway drive, FAST-LIO2 \cite{xu2022fastlio2}, a widely used tightly coupled system, is \hwEndO\,m below the road.
With such an error, a road can no longer be told from the bridge that crosses it, a revisited place is missed because the map expects it at another level, and the slope of the road, which matters for the control of heavy vehicles, is wrong.

Part of this drift is systematic.
For LiDAR-only odometry, our earlier work LEVEL \cite{level} traced it to an effective elevation offset of the beams, which turns flat ground into a shallow cone, and removed it with a constant rotation of the scans.
LEVEL determines this constant at two levels: a sensor value, estimated from the ground cone in the scans alone, and a host value, which refines it for a given odometry, the host, on one sequence with a reference trajectory.
But a constant has a limit: the value at which a host stops drifting changes by about $0.01\dgr$ from route to route.
The few tenths of a degree per kilometre that remain are enough to accumulate \abDeltaAc\,m of height error on the average drive of our experiments with FAST-LIO2.
This paper continues the work of LEVEL and extends it to the use of an IMU.
Gravity replaces the reference trajectory in the calibration of the host value, and it corrects online what no constant can.

That an IMU inside the estimator does not solve the problem already may seem surprising, because the accelerometer senses gravity, and gravity fixes exactly the two angles that drift.
In a tightly coupled estimator, however, the accelerometer mainly carries the velocity from one scan to the next, while the attitude is determined by the registration to the map.
Once the map is tilted, the mismatch with gravity appears as a small, constant acceleration in the body frame, and the filter has a state that explains it perfectly: the accelerometer bias.
The estimate is consistent with all measurements and nevertheless wrong, and nothing inside the estimator asks for a correction.

The information is not missing, it is spread over time.
Within one scan interval the accelerometer says little about the vertical: braking with 1\,m/s$^2$ tilts the specific force by almost $6\dgr$.
Averaged over ten seconds and freed from the acceleration of the vehicle, the same sensor gives, apart from its constant offset, the vertical to a few hundredths of a degree.
An estimator that works scan by scan has no place for such slow information next to thousands of point correspondences, and if it were given more weight there, it would compete with a map that is itself tilted and pulls every corrected pose back.

We therefore place the missing reference outside the estimator (Fig.~\ref{fig:concept}).
The proposed correction layer reads the poses of an unmodified odometry and the raw IMU data, measures the direction of gravity over the last ten seconds, and turns the output trajectory back towards the vertical by a small fraction at every scan.
The correction rotates the frame of the odometry, its map included, against the output; the registration never notices it and has nothing to pull back.
The odometry remains a black box, so that the same layer serves LiDAR-only and LiDAR-inertial systems, filters and factor graphs.

Such a reference is only as good as its own errors, and on a moving vehicle these are not small.
The accelerometer senses the acceleration of the vehicle together with gravity.
An accelerometer offset of 0.01\,m/s$^2$ tilts the measured vertical by $0.06\dgr$, and the offsets of low-cost sensors are ten to twenty times as large.
The vertical to which the trajectory is levelled has to be measured at the start of the drive, often while the vehicle is pulling away.
And a slow reference lags behind an odometry whose tilt keeps growing.
This paper contributes a layer that deals with each of these errors:
\begin{itemize}
\item LEVEL is extended from a constant correction to the use of an IMU, and from LiDAR-only to LiDAR-inertial odometry. The host value is calibrated with gravity, on one drive and without a reference trajectory, and the tilt that the constant leaves is corrected online at the output of the odometry.
\item Gravity is measured with the velocity of the odometry itself, averaged consistently with the specific force. This removes the vehicle acceleration and makes a slow gravity reference usable on a road vehicle.
\item The accelerometer offset and the error of the vertical at the start are estimated online. We show how the two differ from a tilt of the odometry in their dependence on heading and distance, and that this suffices to separate them once the vehicle turns.
\item A low-noise gyroscope reduces the lag of the correction. Whether it is used depends only on its noise at standstill, not on the dataset or the odometry.
\item With one set of parameters, the layer reduces the accumulated height error of four odometry systems on \nTest{} drives from four public datasets, by a factor of \flAcF{} for FAST-LIO2, while the horizontal error stays the same.
\end{itemize}
The code will be released as open source upon acceptance.

\section{Related Work}
\label{sec:related}

\emph{Height drift of LiDAR odometry.}
Ground-aware methods constrain roll, pitch and height with a ground plane \cite{shan2018lego, wei2021groundslam, galeote2023gndlo}.
They need locally planar ground, and since the plane belongs to the map, it offers no absolute reference: a plane that has tilted over a kilometre is as good a plane as before.
Loop closures and satellite positions bound the drift, but both depend on external conditions: a loop closure takes effect only when the vehicle returns to a known place, and until then the drift accumulates; satellite positions need an open sky, are unreliable between tall buildings and are not available in an underground car park.
Gravity, by contrast, gives the vertical direction at any time and in any place.

\emph{Systematic pitch drift.}
A second line of work looks for the source of the drift.
Several pipelines rotate the beams of the KITTI dataset \cite{geiger2012kitti} by a hard-coded $0.205\dgr$.
LEVEL \cite{level}, on which this paper builds, explains this constant and determines it for other LiDARs and odometry systems.
Blanco-Claraco \cite{blanco2026bend} estimates such offsets for six public datasets from gravity and assigns them to the LiDAR.
Range errors at grazing incidence, which depend on the sensor and on the road, cause a drift of the same kind \cite{laconte2019bias}.
We use gravity as well, but calibrate the host value of LEVEL, because four odometry systems with the same LiDAR on the same recording need values that differ by a factor of two (Sec.~\ref{sec:elev}).
The subject of this paper is the tilt that any constant leaves.

\emph{Gravity in LiDAR-inertial odometry.}
Tightly coupled systems carry gravity or the accelerometer bias in their state \cite{xu2022fastlio2, shan2020liosam, he2023pointlio, chen2023dlio, wu2024lioekf}.
Whether gravity is estimated online or kept fixed makes no practical difference as long as the LiDAR constrains the pose \cite{xu2026gravity}, which agrees with our view that the map, not the inertial state, holds the tilt.
Ye \emph{et al.} \cite{ye2019liom} observe that after long operation the map is no longer aligned with gravity and add a rotationally constrained refinement; Nemiroff \emph{et al.} \cite{nemiroff2023gravity} add gravity factors to a pose graph, and Noh \emph{et al.} \cite{garlio} gravity residuals to a radar-LiDAR-inertial front end.
These methods act inside a particular estimator or its back end.
Our layer never feeds anything back and can be attached to any system that outputs poses.

\emph{Attitude from accelerometers in motion.}
Levelling with the accelerometer is the basis of attitude reference systems \cite{mahony2008complementary, kok2017using}.
Such filters low-pass the accelerometer and rely on the gyroscope to carry them over the accelerations of the vehicle, which works for short manoeuvres but not for a car that brakes, accelerates or follows a curve for many seconds.
Inertial navigation separates gravity from the vehicle acceleration with an external velocity, and it is known from inertial alignment that a horizontal accelerometer bias and a tilt cannot be told apart at constant heading \cite{groves2013principles, titterton2004strapdown}.
We take the velocity from the odometry and turn the second fact into an estimator.

\section{Problem Analysis}
\label{sec:problem}

\subsection{From tilt to height}
\label{sec:tilt}
Let $\vect{T}_k = (\vect{R}_k, \vect{p}_k)$ be the pose of the odometry at scan $k$ in its world frame $W$.
If $W$ is tilted against the horizontal, every displacement $\mathrm{d}\vect{s}$ adds a height error $\mathrm{d}h \approx \theta_\parallel\,\|\mathrm{d}\vect{s}\|$, where $\theta_\parallel$ is the slope of the tilted frame in the direction of travel (Fig.~\ref{fig:concept}a).
The height error is thus the integral of the tilt along the road, and it grows as fast as the tilt allows.
A constant tilt of $0.1\dgr$ costs 17\,m over 10\,km.
A tilt that grows by $0.1\dgr$ per kilometre costs 87\,m over the same distance, because the error then increases with the square of the distance.

The direction of travel matters as well.
When the vehicle turns around, $\theta_\parallel$ changes its sign, and the height error of a drive that returns to its start swings back, whereas on a road that keeps its direction it only grows.
A small error at the end of a round trip is therefore no proof of a level trajectory, and to keep the height right, the tilt has to stay small at all times.

\subsection{Why the estimator keeps the tilt}
\label{sec:why}
Two sources inform a LiDAR-inertial estimator about the attitude, the registration and the accelerometer.
Suppose that the trajectory and the map built from it are rotated together by a small angle $\boldsymbol{\Theta}$, so that $\vect{R}' = \Exp(\boldsymbol{\Theta})\vect{R}$, $\vect{p}' = \Exp(\boldsymbol{\Theta})\vect{p}$ and $\vect{v}' = \Exp(\boldsymbol{\Theta})\vect{v}$.
The registration does not notice, because each scan fits the rotated map exactly as it fitted the original one.
The accelerometer enters through $\dot{\vect{v}} = \vect{R}(\vect{f} - \vect{b}_a) + \vect{g}$ with the specific force $\vect{f}$, the accelerometer bias $\vect{b}_a$ and gravity $\vect{g}$.
Inserting the rotated quantities gives
\begin{equation}
\dot{\vect{v}}' = \vect{R}'\big(\vect{f} - \vect{b}_a'\big) + \vect{g}, \qquad \vect{b}_a' \approx \vect{b}_a - \vect{R}'^\top(\boldsymbol{\Theta}\times\vect{g}).
\label{eq:absorb}
\end{equation}
The rotated trajectory satisfies the same equation with a slightly different bias.
A tilt of $0.1\dgr$ calls for 0.017\,m/s$^2$, an ordinary value for a MEMS accelerometer.
Systems that estimate the gravity vector itself, such as FAST-LIO2, can hide the tilt there and need not even change the bias.

Strictly speaking, the two explanations separate when the vehicle turns, because $\boldsymbol{\Theta}$ is fixed in $W$ and a true bias in the body, so that $\vect{b}_a'$ would have to rotate with the heading.
But the bias is modelled as a random walk and may follow, and the evidence against it, a few hundredths of m/s$^2$ in the acceleration between two scans, is weighed against thousands of point residuals that all confirm the tilted map.
The measurements thus do contain gravity, but an estimator that works scan by scan cannot make use of it.
To be effective, it has to be collected over a time that is long compared with a scan interval, and it has to act on the frame $W$ as a whole, out of reach of the registration.
Both are easier outside the estimator.

\section{Correction Layer}
\label{sec:method}

\subsection{Overview}
\label{sec:overview}

\begin{figure*}[t]
\centering
\includegraphics[width=\textwidth]{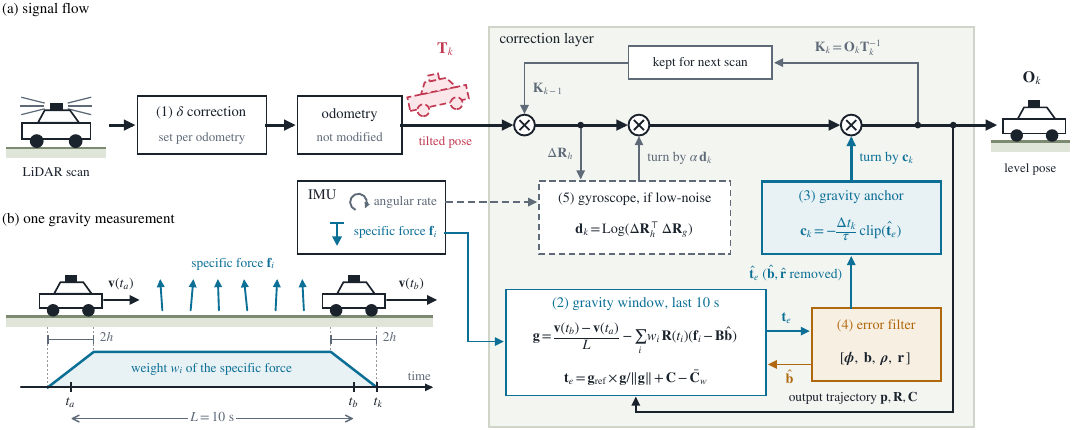}
\caption{The correction layer. (a) Signal flow. The thick line carries the pose. At the circles it is multiplied by the corrections made so far and turned, about its current position, by the gyroscope and the gravity anchor; the dashed part is used only with a low-noise gyroscope. The output trajectory of the last seconds and the specific force give the direction of gravity $\vect{g}$ in the output frame $W$; its rotation against the direction $\vect{g}_\mathrm{ref}$ at the start is the tilt $\vect{t}_e$. The error filter removes the estimated accelerometer offset $\hat{\vect{b}}$ and the estimated error $\hat{\vect{r}}$ of the vertical at the start from it, and the anchor takes back a small part of the rest at every scan. Nothing is fed back into the odometry. (b) One gravity measurement. The velocities at its ends are differences of positions over $\pm h$ and therefore averages themselves; the specific force is averaged with the matching trapezoidal weights ($h$ not to scale).}
\label{fig:method}
\end{figure*}

Fig.~\ref{fig:method}a shows the structure of the layer.
Its output is the pose $\vect{O}_k = \vect{K}_k \vect{T}_k$, where the transform $\vect{K}_k$ accumulates all corrections made so far.
Since $\vect{K}_k$ changes slowly, the output follows the odometry from scan to scan with all its short-term accuracy; over long distances, $\vect{K}_k$ keeps it level.

Five parts work together.
(1)~A small rotation $\delta$ of the scan removes the systematic part of the pitch drift before it arises (Sec.~\ref{sec:elev}).
(2)~A window of the last ten seconds yields the direction of gravity in $W$ and with it the tilt of the output (Sec.~\ref{sec:gravity}).
(3)~The gravity anchor turns the output back by a small part of this tilt at every scan (Sec.~\ref{sec:anchor}).
(4)~A small filter keeps the errors of the gravity reference out of the output (Sec.~\ref{sec:errors}).
(5)~A gyroscope of sufficient quality reduces the lag of the correction (Sec.~\ref{sec:gyro}).
The motion between scans and the heading remain those of the odometry.

\subsection{Elevation correction of the odometry}
\label{sec:elev}

\begin{table}[t]
\centering
\caption{Pitch drift of the odometry on the calibration drives without correction, and the elevation correction $\delta$ (host value) that stops it. Each column contains the same recording of the same LiDAR}
\label{tab:deltas}
\fitcol{\begin{tabular}{@{}lrrrrrr@{}}
\toprule
& \multicolumn{2}{c}{OS1-128} & \multicolumn{2}{c}{OS1-64} & \multicolumn{2}{c}{Alpha Prime} \\
\cmidrule(lr){2-3}\cmidrule(lr){4-5}\cmidrule(l){6-7}
Odometry & drift & $\delta$ & drift & $\delta$ & drift & $\delta$ \\
& ($\dgr$/km) & ($\dgr$) & ($\dgr$/km) & ($\dgr$) & ($\dgr$/km) & ($\dgr$) \\
\midrule
FAST-LIO2 & $2.0$ & $0.065$ & $-5.0$ & $-0.187$ & $1.0$ & $0.065$ \\
LIO-SAM & $0.8$ & $0.092$ & $-5.5$ & $-0.296$ & $0.2$ & $0.068$ \\
KISS-ICP & $3.1$ & $0.123$ & $-2.9$ & $-0.137$ & $1.2$ & $0.070$ \\
GenZ-ICP & $3.5$ & $0.135$ & $-3.2$ & $-0.140$ & $1.2$ & $0.067$ \\
\bottomrule
\end{tabular}
}
\end{table}

The tilt of an odometry has a systematic part.
On the road, the pitch of the estimated trajectory drifts at a nearly constant rate per distance, always to the same side; Table~\ref{tab:deltas} lists rates of up to several degrees per kilometre.
At highway speed, an anchor alone cannot keep up with such a drift (Sec.~\ref{sec:anchor}), so this part is removed at its origin, as in LEVEL \cite{level}.

Every point of a scan is rotated by a small angle $\delta$ about the horizontal axis perpendicular to its azimuth before the scan enters the odometry.
A point at the horizontal distance $\ell$ and the height $z$ in the sensor frame moves to $\ell' = \ell\cos\delta - z\sin\delta$ and $z' = z\cos\delta + \ell\sin\delta$.
Flat ground thereby becomes a shallow cone, and the registration, which can only move the scan rigidly, answers the mismatch between cone and map with a small pitch that repeats from scan to scan.
The result is a pitch drift proportional to $\delta$, of \slLo{} to $\slHi\dgr$ per kilometre for every degree of $\delta$ with the systems and LiDARs examined here, and one value of $\delta$ cancels the drift of the odometry itself.

LEVEL distinguishes two values of $\delta$.
The sensor value is a property of the LiDAR and follows from the ground cone in the raw scans.
The host value refines it for the odometry that receives the scans, because a host is in general not free of drift at the sensor value.
The elevation of the beams is not the only thing that makes near and far points of the road disagree; range errors at grazing incidence \cite{laconte2019bias} do so as well, and so do the way in which an odometry subsamples and weights the points and the way in which it averages them in its map.
The trajectory shows only the sum, and it is the sum that has to vanish here.
We therefore use the host value, that is, the correction that an odometry needs with a given LiDAR.
Table~\ref{tab:deltas} shows how much depends on it.
On the same recording of the Ouster OS1-128, the pitch drifts by \drlsOdy$\dgr$ per kilometre with LIO-SAM, by \drflOdy$\dgr$ with FAST-LIO2, and by \drkiOdy{} and \drgzOdy$\dgr$ with KISS-ICP and GenZ-ICP; the corrections that stop it range from \deflOdy{} to \degzOdy$\dgr$, on both sides of the sensor value of $0.104\dgr$ that LEVEL finds for this LiDAR.
With another LiDAR the same odometry needs another value: on the OS1-64, $\delta$ is negative for all four systems, whereas on the Alpha Prime the four values nearly coincide.
With all three LiDARs, LIO-SAM is the least sensitive to $\delta$, which fits the small step towards the attitude of the IMU that it takes at every scan (Sec.~\ref{sec:results}).
We therefore calibrate $\delta$ for each odometry together with the LiDAR it runs on.

LEVEL finds the host value on a sequence with a reference trajectory.
With an IMU, the reference is no longer needed, because gravity shows the drift just as well.
The odometry is run with two or three trial values of $\delta$; the direction of gravity~\eqref{eq:gravity}, seen in the frame of each trajectory, gives its pitch drift per kilometre, and $\delta$ is the zero crossing of the straight line through these rates.
For KISS-ICP and GenZ-ICP, the main hosts of LEVEL, the values found in this way agree with those that LEVEL found with the reference to about $\lvDiffBor\dgr$ on the same drive (Boreas-RT) and to about $\lvDiffOdy\dgr$ on a different one (Odyssey), which is the dependence on the route.
With the values of Table~\ref{tab:deltas}, the drift on the calibration drives is below $\drMax\dgr$ per kilometre.
On other roads a part remains, between \hwDriftLo{} and $\hwDriftHi\dgr$ per kilometre for FAST-LIO2 on the highway drives of Odyssey, and is left to the anchor.
For a forward-looking solid-state LiDAR, the rotation amounts to a constant pitch of the sensor and has no effect on the drift, and $\delta = 0$.

\subsection{Gravity seen through the trajectory}
\label{sec:gravity}

Over a window $[t_a, t_b]$ of length $L$, the output trajectory and the IMU together give gravity in $W$,
\begin{equation}
\vect{g} = \frac{\vect{v}(t_b) - \vect{v}(t_a)}{L} - \sum_i w_i\,\vect{R}(t_i)\big(\vect{f}_i - \vect{B}\hat{\vect{b}}\big),
\label{eq:gravity}
\end{equation}
where $\vect{f}_i$ is the specific force, $\hat{\vect{b}} = (\hat b_x, \hat b_y)$ the estimated horizontal accelerometer offset in the body frame, $\vect{B} = [\vect{e}_x\;\vect{e}_y]$, and $\vect{v}(t) = [\vect{p}(t+h) - \vect{p}(t-h)]/2h$.
The first term is the mean acceleration of the vehicle, the second the mean specific force; their difference is gravity.
Where an attitude filter hopes that the accelerations of the vehicle average out, \eqref{eq:gravity} subtracts them.
The odometry is well suited to provide the velocity, because its motion over a second is accurate to centimetres even when its attitude has drifted: an error of 0.02\,m/s in the difference of the two velocities tilts $\vect{g}$ by only $0.01\dgr$ if $L$ is ten seconds.

Both means must cover the same time.
A velocity obtained from positions over $\pm h$ is itself an average, and inserting it into the first term of \eqref{eq:gravity} yields a weighted mean of the acceleration,
\begin{equation}
\frac{\vect{v}(t_b) - \vect{v}(t_a)}{L} = \int w(t)\,\ddot{\vect{p}}(t)\,\mathrm{d}t ,
\label{eq:kernel}
\end{equation}
where $w$ is the convolution of a box of length $L$ with a box of length $2h$, a trapezoid that rises and falls linearly at the ends of the window (Fig.~\ref{fig:method}b).
The specific force has to be averaged with the same weights, $w_i \propto w(t_i)$.
Uniform weights make no difference at steady speed, but they do when the vehicle pulls away or brakes at one end of the window, and the window at the start of a drive, which defines the reference, is exactly such a case.
Evaluated with the reference trajectories of the \winN{} longest Odyssey drives, so that the odometry plays no role, the first window of a drive is wrong by $\winUni\dgr$ with uniform and by $\winTrap\dgr$ with matched weights (RMS), the latter being the level of the accelerometer offset itself.

\subsection{Gravity anchor}
\label{sec:anchor}
Gravity has practically the same direction all along the drive; the curvature of the Earth turns it by only $0.09\dgr$ in 10\,km.
As long as the output does not tilt any further, $\vect{g}$ therefore points where it pointed at the start, whatever the vehicle does; if the output has tilted by some angle since, $\vect{g}$ appears rotated by the same angle.
The anchor turns this observation into a correction in three steps (Fig.~\ref{fig:method}a).

\emph{Measuring the tilt.}
The first complete window defines the reference direction $\vect{g}_\mathrm{ref}$, and
\begin{equation}
\vect{t}_m = \vect{g}_\mathrm{ref} \times \vect{g}/\|\vect{g}\|
\label{eq:tm}
\end{equation}
is the tilt seen by a later one, a rotation vector perpendicular to gravity.

\emph{Accounting for the delay.}
The window lies in the past; its centre is $L/2 + h$ old.
Corrections made since then are not yet visible in it, and an anchor that ignored this would correct the same tilt again and again and overshoot.
Adding them,
\begin{equation}
\vect{t}_e = \vect{t}_m + \vect{C} - \bar{\vect{C}}_w
\label{eq:te}
\end{equation}
with the sum $\vect{C}$ of all corrections and its mean $\bar{\vect{C}}_w$ over the window, gives the present tilt, in the manner of a Smith predictor \cite{smith1957closer}.

\emph{Turning back.}
At every scan the anchor turns the output by
\begin{equation}
\vect{c}_k = -\frac{\Delta t_k}{\tau}\,\mathrm{clip}(\hat{\vect{t}}_e),
\label{eq:pull}
\end{equation}
where $\hat{\vect{t}}_e$ is $\vect{t}_e$ without the estimated errors of the reference (Sec.~\ref{sec:errors}).
With a time constant of $\tau = 10$\,s and ten scans per second, one step is a hundredth of the measured tilt, so that $0.1\dgr$ are taken back in steps of $0.001\dgr$, far below what a user of the pose would notice.
The clip limits $\hat{\vect{t}}_e$ to $1\dgr$, so that a single wrong window, after a slip of the odometry for example, cannot turn the trajectory abruptly.
The component of $\vect{c}_k$ about the vertical is discarded, so that the heading is never changed, and the rotation is applied about the current position, so that the path remains continuous.

\emph{Slopes and manoeuvres.}
The anchor responds to a tilt of the map, not to the slope of the road.
On a slope, the attitude $\vect{R}(t_i)$ contains the real pitch of the vehicle, the specific force is rotated with it, and $\vect{g}$ remains vertical (Fig.~\ref{fig:concept}c).
The accelerations of braking, pulling away and cornering are removed by the first term of~\eqref{eq:gravity}.

\emph{Response.}
A tilt that appears suddenly decays with the time constant $\tau$.
A tilt that keeps growing is not removed completely.
If the odometry drifts by $\rho$ per metre at the speed $v$, the output settles at the tilt
\begin{equation}
\phi_\infty = \rho\,v\,(\tau + L/2 + h),
\label{eq:lag}
\end{equation}
where $\tau$ is the lag of the slow correction and $L/2 + h$ the age of the measurement, together 15.5\,s.
Fig.~\ref{fig:errors}a illustrates this with the drift of FAST-LIO2 on Highway1.
With the elevation correction, the odometry drifts by $\lagRhoD\dgr$ per kilometre, and at the mean speed of \lagV\,m/s the output is tilted by $\lagTiltD\dgr$, which costs \lagCostD\,m of height per kilometre.
Without it, the drift is $\lagRhoO\dgr$ per kilometre, the lag $\lagTiltO\dgr$, and the cost \lagCostO\,m per kilometre.
The anchor turns an unbounded tilt into a bounded one; how low the bound is depends on the drift that reaches it, hence the elevation correction and the gyroscope.

\subsection{Errors of the reference}
\label{sec:errors}

\begin{figure*}[t]
\centering
\includegraphics[width=\textwidth]{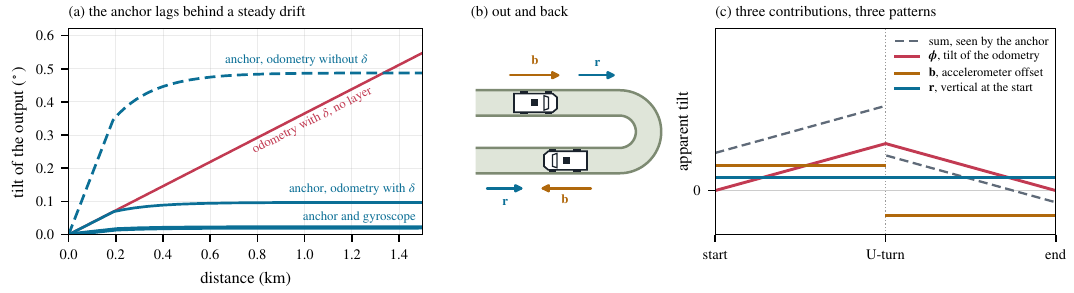}
\caption{What limits a gravity reference. (a) Lag: tilt of the output behind an odometry that drifts at the constant rates measured for FAST-LIO2 on Highway1, with a perfect reference. (b, c) Errors of the reference on an out-and-back drive. The effect of an accelerometer offset $\vect{b}$ is fixed to the vehicle and flips at the U-turn, the error $\vect{r}$ of the vertical at the start is fixed in $W$ and stays, and the tilt $\boldsymbol{\phi}$ of the odometry follows the displacement. The anchor sees only the sum; the turn separates the parts.}
\label{fig:errors}
\end{figure*}

Two errors of the reference would be built into the output.
An accelerometer offset $\vect{b}$ tilts every measurement by $\|\vect{b}\|/\|\vect{g}\|$ in a direction that is fixed to the vehicle.
The error $\vect{r}$ of $\vect{g}_\mathrm{ref}$ tilts all measurements alike in a direction that is fixed in $W$.
In a single window, neither can be told from a tilt $\boldsymbol{\phi}$ of the odometry.

They differ in how they evolve along a drive (Fig.~\ref{fig:errors}b, c).
The tilt $\boldsymbol{\phi}$ is zero at the start and follows the displacement, because a systematic drift pitches the trajectory in the direction of travel.
The error $\vect{r}$ is there from the beginning and does not change.
The effect of $\vect{b}$ turns with the vehicle: a change of heading by $\Delta\psi$ changes it by $2\sin(\Delta\psi/2)\,\|\vect{b}\|/\|\vect{g}\|$, that is, by 1.4 times its size in a right-angle turn and by twice its size in a U-turn, while $\boldsymbol{\phi}$ and $\vect{r}$ remain what they were before the turn.
One turn is enough to reveal the offset; the windows on either side of it average the noise.

A Kalman filter with the state $[\boldsymbol{\phi}, \vect{b}, \boldsymbol{\rho}, \vect{r}]$ makes use of this, where $\boldsymbol{\rho}$ is the drift of $\boldsymbol{\phi}$ per metre along and across the direction of travel.
At every scan, $\boldsymbol{\phi}$ is propagated with the displacement $\Delta\vect{p}$ and the applied correction,
\begin{equation}
\boldsymbol{\phi} \leftarrow \boldsymbol{\phi} + [\Delta\vect{p},\,\vect{J}\Delta\vect{p}]\,\boldsymbol{\rho} + \vect{E}^\top\vect{c}_k ,
\label{eq:predict}
\end{equation}
where $\vect{E}$ holds two unit vectors orthogonal to $\vect{g}_\mathrm{ref}$, $\Delta\vect{p}$ is expressed in this basis, and $\vect{J}$ rotates by $90\dgr$; $\boldsymbol{\phi}$, $\vect{b}$ and $\boldsymbol{\rho}$ follow random walks, and $\vect{r}$ is constant.
The measurement is the tilt~\eqref{eq:te},
\begin{equation}
\begin{aligned}
\vect{E}^\top\vect{t}_e + \vect{H}\hat{\vect{b}} &= \boldsymbol{\phi} + \vect{H}\vect{b} + \vect{r} + \vect{n},\\
\vect{H} &= -\vect{E}^\top[\vect{g}_\mathrm{ref}]_\times \bar{\vect{R}}_w \vect{B}/\|\vect{g}\| ,
\end{aligned}
\label{eq:offset}
\end{equation}
where $\bar{\vect{R}}_w$ is the mean attitude over the window with the weights $w_i$, and the term $\vect{H}\hat{\vect{b}}$ restores the part of the offset that was already removed in~\eqref{eq:gravity}.
The heading enters through $\bar{\vect{R}}_w$, and it is the only quantity in \eqref{eq:offset} that tells $\vect{b}$ from $\vect{r}$.
The window that defines $\vect{g}_\mathrm{ref}$ is an ordinary measurement of the value zero, taken when $\boldsymbol{\phi} = \vect{0}$.

The anchor acts on what is left when the estimated errors are taken out of the measured tilt,
\begin{equation}
\hat{\vect{t}}_e = \vect{t}_e - \vect{E}\big[\vect{H}\,(\hat{\vect{b}}^+ - \hat{\vect{b}}) + \hat{\vect{r}}^+\big],
\label{eq:clean}
\end{equation}
where the superscript $+$ marks the estimates after the update.
The estimates of $\boldsymbol{\phi}$ and $\boldsymbol{\rho}$ are not used for the correction; they only explain that part of the measurements which is neither offset nor start error.
The anchor thus follows the measured tilt and not a model of the drift, and it does no harm if the drift is less regular than \eqref{eq:predict} assumes.

On a straight road $\vect{H}$ is constant, the offset cannot be told from the other errors, and its estimate rests on the prior.
A prior that is too wide lets the noise of the first minute pass as an offset, which the anchor would then turn into a height error.
The standard deviation $\sigma_b$ of the prior, which has zero mean, therefore follows the quality of the IMU: it is the upper 95\,\% confidence limit given the two offset components observed on the calibration drive, 4.4 times their RMS (values in Sec.~\ref{sec:setup}).

\subsection{Reducing the lag with a gyroscope}
\label{sec:gyro}
Gravity is measured with a delay, and the anchor takes back only a small part of the tilt at a time; until the correction takes effect, the tilt of the output grows with that of the odometry, which is the lag~\eqref{eq:lag}.
The lag shrinks if a gyroscope holds the tilt during this time.
A gyroscope does not share the drift of the odometry; its error grows with time instead of distance.
For every scan interval we integrate the bias-corrected angular rate to the rotation $\Delta\vect{R}_g$ and compare it with the increment $\Delta\vect{R}_h$ of the odometry, $\vect{d}_k = \Log(\Delta\vect{R}_h^\top\Delta\vect{R}_g)$.
The horizontal part of $\vect{d}_k$, expressed in $W$, is added to the output with the weight
\begin{equation}
\alpha = \frac{\sigma_h^2}{\sigma_h^2 + \sigma_g^2}, \quad
\begin{aligned} \sigma_h^2 &= q_h v H + r_h (vH)^2,\\ \sigma_g^2 &= q_g H + P_b H^2, \end{aligned}
\label{eq:weight}
\end{equation}
that is, according to which source is expected to be the better one over the horizon $H = 15$\,s, about the time that the anchor needs to respond.
The tilt error of the odometry grows with the distance $vH$, that of the gyroscope with time and with the variance $P_b$ of its bias.
The weight is therefore about 0.3 in a parking garage and 0.8 on a highway, where the lag of the anchor matters most.
Only the share $1-\alpha$ of the drift of the odometry reaches the output, and the lag shrinks by the same factor, from \lagTiltD{} to $\lagTiltG\dgr$ in the example of Fig.~\ref{fig:errors}a.

The bias of the gyroscope and its rate of change are estimated by a second small Kalman filter from two kinds of measurements.
While the vehicle moves slower than 3\,m/s, the odometry is the better source, and the accumulated difference $\sum\vect{d}_k$ shows the bias directly.
At any speed, two consecutive gravity windows, evaluated in the frame of the integrated gyroscope, must yield the same direction of gravity, and a difference is the integrated bias.
Pairs between which the heading changes by more than $30\dgr$ are skipped, because the accelerometer offset turns with the vehicle; the noise of the pairs is adapted online \cite{sage1969adaptive}, and large innovations are down-weighted \cite{huber1964robust}.

The blend helps only if the gyroscope is better than the odometry over a few seconds.
We enable it for sensors whose angular random walk, measured at standstill, is below 0.3\,\arw{}.
Of the four sensors in our experiments, two lie well below this limit and two well above it (Sec.~\ref{sec:setup}).

\subsection{Calibration, parameters and cost}
\label{sec:param}

\begin{algorithm}[t]
\caption{Correction layer, one scan}
\label{alg:layer}
\footnotesize
\begin{algorithmic}[1]
\Require pose $\vect{T}_k$ of the odometry, IMU samples up to $t_k$
\Ensure corrected pose $\vect{O}_k$
\State $\vect{O}_k \gets \vect{K}_{k-1}\vect{T}_k$
\If{gyroscope in use}
  \State $\vect{d}_k \gets \Log(\Delta\vect{R}_h^\top\Delta\vect{R}_g)$
  \State turn $\vect{O}_k$ by the horizontal part of $\alpha\,\vect{d}_k$ \Comment{\eqref{eq:weight}}
\EndIf
\State propagate $\boldsymbol{\phi}, \vect{b}, \boldsymbol{\rho}, \vect{r}$ \Comment{\eqref{eq:predict}}
\State $\vect{g} \gets$ gravity over the latest window \Comment{\eqref{eq:gravity}}
\If{first complete window}
  \State $\vect{g}_\mathrm{ref} \gets \vect{g}/\|\vect{g}\|$; update the filter with the value zero
\Else
  \State $\vect{t}_e \gets \vect{g}_\mathrm{ref}\times\vect{g}/\|\vect{g}\| + \vect{C} - \bar{\vect{C}}_w$ \Comment{\eqref{eq:tm}, \eqref{eq:te}}
  \State update the filter with $\vect{t}_e$; $\hat{\vect{t}}_e \gets \vect{t}_e$ without $\hat{\vect{b}}, \hat{\vect{r}}$ \Comment{\eqref{eq:offset}, \eqref{eq:clean}}
  \State $\vect{c}_k \gets -(\Delta t_k/\tau)\,\mathrm{clip}(\hat{\vect{t}}_e)$, vertical part removed \Comment{\eqref{eq:pull}}
  \State turn $\vect{O}_k$ by $\vect{c}_k$ about its position; $\vect{C} \gets \vect{C} + \vect{c}_k$
\EndIf
\State $\vect{K}_k \gets \vect{O}_k\vect{T}_k^{-1}$; store $\vect{O}_k$ and $\vect{C}$ for the last $L + 2h$
\end{algorithmic}
\end{algorithm}

\begin{table}[t]
\centering
\caption{Parameters of the layer, the same in all experiments}
\label{tab:params}
\fitcol{\begin{tabular}{@{}llr@{}}
\toprule
Part & Parameter & Value \\
\midrule
Gravity window & length $L$; half width $h$ & 10\,s; 0.5\,s \\
Gravity anchor & time constant $\tau$; clip & 10\,s; $1\dgr$ \\
Error filter & noise of one window (variance times $L/\Delta t_k$) & $0.2\dgr$ \\
 & random walk of $\boldsymbol{\phi}$ & $0.01\dgr/\sqrt{\mathrm{m}}$, $0.01\dgr/\sqrt{\mathrm{s}}$ \\
 & prior and random walk of $\vect{b}$ & $\sigma_b$; $\sigma_b/600$ per $\sqrt{\mathrm{s}}$ \\
 & prior and random walk of $\boldsymbol{\rho}$ & $3\dgr$/km; $1\,(\dgr/\mathrm{km})/\sqrt{\mathrm{km}}$ \\
 & prior of $\vect{r}$ & $3\dgr$ \\
Gyroscope blend & horizon $H$ & 15\,s \\
 & $q_h$ & $4.5\cdot10^{-5}$\,deg$^2$/m \\
 & $r_h$ & $9.7\cdot10^{-8}$\,deg$^2$/m$^2$ \\
 & $q_g$ & $5.4\cdot10^{-5}$\,deg$^2$/s \\
 & prior and random walk of the bias & $0.3\dgr$/s; $10^{-4}\,(\dgr/\mathrm{s})/\sqrt{\mathrm{s}}$ \\
 & spacing and noise floor of the gravity pairs & 10\,s; $0.04\dgr$ \\
\bottomrule
\end{tabular}}
\end{table}

Algorithm~\ref{alg:layer} summarises the computation for one scan.
Three quantities have to be calibrated, on a single drive per dataset and without a reference trajectory: the elevation correction $\delta$ of the odometry, the prior $\sigma_b$ of the accelerometer offset, and, if the gyroscope is used, its time shift and rotation against the odometry, which follow from matching the angular rates of the two \cite{kabsch1976solution}.
All other parameters are the same in all experiments (Table~\ref{tab:params}).
Successive windows overlap almost completely, so the variance of a gravity measurement is multiplied by the number of scans per window; the filter then treats ten seconds of windows as one independent measurement.

The layer is causal and needs no more memory than the last eleven seconds of poses and IMU samples.
A drive of 12\,km takes 1.6\,s on one CPU core, about 0.2\,ms per scan, which is negligible next to the odometry.

\section{Experiments}
\label{sec:exp}

\subsection{Setup}
\label{sec:setup}

\begin{table}[t]
\centering
\caption{Datasets and inertial sensors, with the number and total length of the test drives. ARW: angular random walk of the gyroscope at standstill (\arw); $\sigma_b$: prior of the accelerometer offset, expressed as a tilt}
\label{tab:data}
\fitcol{\begin{tabular}{@{}lllrrrr@{}}
\toprule
Dataset & LiDAR & IMU & drives & km & ARW & $\sigma_b$ \\
\midrule
Odyssey \cite{odyssey} & Ouster OS1-128 & iNAT-M300 & \nOdy & \kmOdy & \arwOdy & $\sbOdy\dgr$ \\
Boreas-RT \cite{lisus2026boreasrt} & Alpha Prime & DMU41 & \nBor & \kmBor & \arwBor & $\sbBor\dgr$ \\
MulRan \cite{kim2020mulran} & Ouster OS1-64 & MTi-300 & \nMr & \kmMr & \arwMr & $\sbMr\dgr$ \\
NTU4DRadLM \cite{zhang2023ntu4dradlm} & Livox Horizon & built-in & \nNtu & \kmNtu & \arwNtu & $\sbNtu\dgr$ \\
\bottomrule
\end{tabular}}
\end{table}

\emph{Data.}
We use four public datasets that cover city, suburban, country and highway traffic as well as parking garages, with spinning and solid-state LiDARs and with four MEMS inertial sensors whose gyroscope noise differs by a factor of ten (Table~\ref{tab:data}).
The drives come from eleven of the twelve routes of Odyssey, from the environments DCC, KAIST and Riverside of MulRan, and from two of the three car loops of NTU4DRadLM (the reference height of the third contradicts GNSS and barometer); Boreas-RT contributes eight drives.
Six of the Odyssey and five of the Boreas-RT drives are left out, most of them in tunnels, because on at least 15\,\% of their scans, or over at least 500\,m in one piece, the scans hardly constrain the motion along the road.
One drive of each dataset is reserved for calibration; all averages are taken over the remaining \nTest{} drives.

\emph{Odometry.}
FAST-LIO2 \cite{xu2022fastlio2} is a tightly coupled filter and serves as the main test case.
LIO-SAM \cite{shan2020liosam} represents factor-graph methods and is used without loop closure.
KISS-ICP \cite{vizzo2023kiss} and GenZ-ICP \cite{lee2025genz}, the main hosts of LEVEL, use the LiDAR only; the layer turns them into LiDAR-inertial systems.
All systems run with the authors' code and parameters.
Only LIO-SAM needed two changes: the speed at which it resets itself was raised above that of the highway drives, and the compensation of the vehicle's translation within a scan, which is disabled in the released code, was enabled, because without it the heading drifts by several degrees per kilometre.
In addition, the IMU record of Boreas-RT is interrupted for about 0.3\,s once a minute, which breaks the preintegration of LIO-SAM; for LIO-SAM alone, these gaps are bridged by linear interpolation, while the layer reads the original record.

\emph{Metrics.}
We report two height errors.
The \emph{accumulated} error is what a user of the odometry experiences.
The first pose of the estimate is placed on the reference, and the height difference
\begin{equation}
e_i = \vect{u}^\top\big[\vect{A}\,(\vect{p}_i - \vect{p}_0) - (\vect{p}^\mathrm{ref}_i - \vect{p}^\mathrm{ref}_0)\big]
\label{eq:acc}
\end{equation}
is followed along the drive without any further alignment; $\vect{u}$ is the true vertical, and the rotation $\vect{A}$ makes the first attitudes of the two trajectories coincide.
On Odyssey, $\vect{A}$ includes a constant tilt of $\odyTilt\dgr$ between the LiDAR and the body frame of the reference, determined from the turns of the vehicle as in \cite{level}.
We report the RMS of $e_i$.
The \emph{aligned} error is the RMS height error after a rigid alignment of the whole trajectory to the reference \cite{zhang2018tutorial}.
It is common in the literature, but the alignment absorbs a constant tilt and with it much of what a user would see: on Highway1, \hwAcO\,m of accumulated error shrink to \hwAlO\,m.
The horizontal error is the RMS after an alignment in position and heading.

Two details matter at this level of accuracy.
Heights are compared as altitudes: a trajectory that is levelled to gravity follows the curvature of the Earth by itself, whereas a free-running odometry and the reference of Boreas-RT are Cartesian, and the difference, up to 5\,m on the drives used here, is added to them.
And where the attitude of the reference is not accurate enough to provide the vertical at the start (MulRan, NTU4DRadLM), it is measured with the accelerometer over the first ten seconds, corrected for the offset found on the calibration drive, and is the same for all methods.

\subsection{Height accuracy}
\label{sec:results}

\begin{table}[t]
\centering
\caption{Mean errors over the test drives in metres, for the original odometry (orig.) and with the correction layer (corr.)}
\label{tab:summary}
\fitcol{\begin{tabular}{@{}llrrrrrrr@{}}
\toprule
& & & \multicolumn{2}{c}{aligned} & \multicolumn{2}{c}{accumulated} & \multicolumn{2}{c}{horizontal} \\
\cmidrule(lr){4-5}\cmidrule(lr){6-7}\cmidrule(l){8-9}
Odometry & Dataset & drives & orig. & corr. & orig. & corr. & orig. & corr. \\
\midrule
FAST-LIO2 & Odyssey & 26 & 11.5 & \textbf{0.21} & 103 & \textbf{0.88} & 5.28 & 4.61 \\
 & MulRan & 8 & 10.1 & \textbf{1.28} & 23.5 & \textbf{2.48} & 8.37 & 7.41 \\
 & Boreas-RT & 2 & 9.80 & \textbf{1.31} & 66.2 & \textbf{2.45} & 24.7 & 24.4 \\
 & NTU4DRadLM & 1 & 11.3 & \textbf{2.45} & 18.5 & \textbf{2.76} & 4.52 & 4.25 \\
 & \emph{all} & 37 & 11.1 & \textbf{0.56} & 81.4 & \textbf{1.36} & 6.98 & 6.27 \\
\addlinespace
LIO-SAM & Odyssey & 26 & 3.17 & \textbf{0.33} & 71.4 & \textbf{2.28} & 6.75 & 7.60 \\
 & MulRan & 8 & 32.4 & \textbf{2.78} & 74.8 & \textbf{5.34} & 8.79 & 9.31 \\
 & Boreas-RT & 2 & 11.1 & \textbf{2.66} & 24.1 & \textbf{4.06} & 41.7 & 39.6 \\
 & NTU4DRadLM & 1 & 20.3 & \textbf{2.19} & 33.8 & \textbf{2.59} & 2.94 & 1.80 \\
 & \emph{all} & 37 & 10.4 & \textbf{1.04} & 68.5 & \textbf{3.05} & 8.98 & 9.54 \\
\addlinespace
KISS-ICP & Odyssey & 26 & 15.8 & \textbf{0.40} & 141 & \textbf{2.23} & 8.61 & 11.6 \\
 & MulRan & 8 & 5.80 & \textbf{1.14} & 15.5 & \textbf{2.30} & 15.1 & 14.8 \\
 & Boreas-RT & 2 & 11.9 & \textbf{1.12} & 97.4 & \textbf{2.87} & 35.9 & 35.0 \\
 & NTU4DRadLM & 1 & 9.99 & \textbf{2.69} & 16.0 & \textbf{5.85} & 5.30 & 4.65 \\
 & \emph{all} & 37 & 13.3 & \textbf{0.66} & 108 & \textbf{2.37} & 11.4 & 13.4 \\
\addlinespace
GenZ-ICP & Odyssey & 26 & 19.2 & \textbf{0.27} & 174 & \textbf{1.53} & 16.0 & 10.9 \\
 & MulRan & 8 & 7.18 & \textbf{1.12} & 16.6 & \textbf{2.69} & 23.7 & 23.5 \\
 & Boreas-RT & 2 & 9.76 & \textbf{1.53} & 88.7 & \textbf{3.08} & 43.9 & 40.6 \\
 & NTU4DRadLM & 1 & 8.64 & \textbf{2.10} & 13.0 & \textbf{2.37} & 5.21 & 4.68 \\
 & \emph{all} & 37 & 15.8 & \textbf{0.57} & 131 & \textbf{1.89} & 18.9 & 15.1 \\
\bottomrule
\end{tabular}
}
\end{table}

\begin{figure*}[t]
\centering
\includegraphics[width=\textwidth]{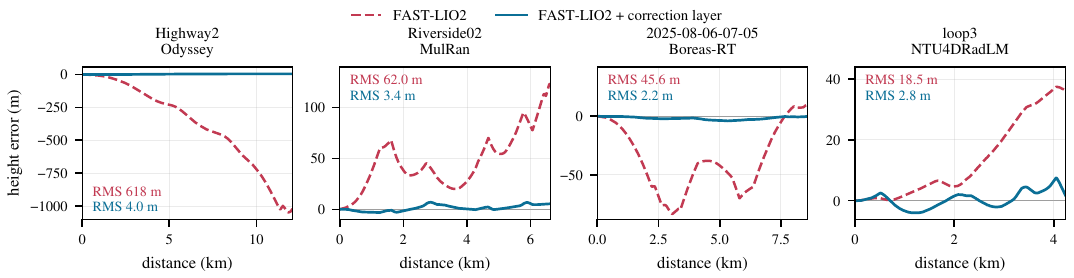}
\caption{Accumulated height error of FAST-LIO2 along one drive of each dataset, without and with the correction layer. All curves start at zero; nothing is aligned afterwards.}
\label{fig:profiles}
\end{figure*}

\begin{table*}[t]
\centering
\caption{Height error of every drive in metres, for the original odometry (orig.) and with the correction layer (corr.). $^\dagger$ calibration drive, not part of any average.}
\label{tab:drives}
\scriptsize\renewcommand{\arraystretch}{0.94}
\fittext{\begin{tabular}{@{}lr@{\hspace{9pt}}rrrr@{\hspace{9pt}}rrrr@{\hspace{9pt}}rrrr@{\hspace{9pt}}rrrr@{}}
\toprule
& & \multicolumn{4}{c}{FAST-LIO2} & \multicolumn{4}{c}{LIO-SAM} & \multicolumn{4}{c}{KISS-ICP} & \multicolumn{4}{c}{GenZ-ICP} \\
\cmidrule(lr){3-6}\cmidrule(lr){7-10}\cmidrule(lr){11-14}\cmidrule(lr){15-18}
& & \multicolumn{2}{c}{aligned} & \multicolumn{2}{c}{accumulated} & \multicolumn{2}{c}{aligned} & \multicolumn{2}{c}{accumulated} & \multicolumn{2}{c}{aligned} & \multicolumn{2}{c}{accumulated} & \multicolumn{2}{c}{aligned} & \multicolumn{2}{c}{accumulated} \\
Drive & km & orig. & corr. & orig. & corr. & orig. & corr. & orig. & corr. & orig. & corr. & orig. & corr. & orig. & corr. & orig. & corr. \\
\midrule
\multicolumn{18}{@{}l}{\emph{Odyssey}} \\
\quad Beltway1 & 1.8 & 1.91 & \textbf{0.17} & 11.4 & \textbf{0.67} & 1.57 & \textbf{0.30} & 3.75 & \textbf{2.10} & 1.94 & \textbf{0.14} & 13.1 & \textbf{0.52} & 2.18 & \textbf{0.14} & 14.5 & \textbf{0.77} \\
\quad Beltway2 & 1.7 & 1.80 & \textbf{0.04} & 13.0 & \textbf{0.36} & 1.17 & \textbf{0.09} & 3.90 & \textbf{1.71} & 1.76 & \textbf{0.14} & 13.4 & \textbf{0.48} & 2.04 & \textbf{0.07} & 15.3 & \textbf{0.72} \\
\quad Beltway3 & 1.7 & 1.83 & \textbf{0.04} & 12.7 & \textbf{0.46} & 1.40 & \textbf{0.21} & 4.59 & \textbf{1.93} & 1.86 & \textbf{0.27} & 14.6 & \textbf{2.65} & 2.13 & \textbf{0.20} & 16.7 & \textbf{1.00} \\
\quad CountryRoad2 & 8.8 & 12.2 & \textbf{0.75} & 100 & \textbf{0.93} & 5.06 & \textbf{2.15} & 46.3 & \textbf{3.47} & 19.1 & \textbf{0.50} & 148 & \textbf{1.20} & 23.5 & \textbf{0.88} & 166 & \textbf{2.12} \\
\quad CountryRoad3 & 8.8 & 12.9 & \textbf{1.39} & 101 & \textbf{1.31} & 5.10 & \textbf{1.69} & 42.2 & \textbf{2.41} & 22.7 & \textbf{1.46} & 153 & \textbf{2.62} & 26.6 & \textbf{0.77} & 172 & \textbf{0.80} \\
\quad Highway1 & 12.1 & 67.6 & \textbf{0.39} & 615 & \textbf{4.34} & 10.7 & \textbf{0.56} & 259 & \textbf{5.61} & 102 & \textbf{1.37} & 903 & \textbf{12.3} & 125 & \textbf{0.93} & 1108 & \textbf{6.60} \\
\quad Highway2 & 12.1 & 69.7 & \textbf{0.54} & 618 & \textbf{4.03} & 10.5 & \textbf{0.64} & 240 & \textbf{6.75} & 100 & \textbf{1.35} & 884 & \textbf{7.37} & 127 & \textbf{0.92} & 1175 & \textbf{8.11} \\
\quad Highway3 & 12.1 & 68.4 & \textbf{0.50} & 533 & \textbf{1.69} & 15.1 & \textbf{0.95} & 868 & \textbf{26.0} & 93.8 & \textbf{2.86} & 796 & \textbf{14.5} & 119 & \textbf{1.17} & 1031 & \textbf{7.51} \\
\quad InnerCity1 & 1.3 & 1.66 & \textbf{0.06} & 14.9 & \textbf{0.79} & 1.42 & \textbf{0.05} & 13.1 & \textbf{0.51} & 1.45 & \textbf{0.10} & 12.8 & \textbf{2.17} & 1.59 & \textbf{0.08} & 14.2 & \textbf{0.28} \\
\quad InnerCity2 & 1.2 & 1.53 & \textbf{0.05} & 10.1 & \textbf{0.09} & 2.80 & \textbf{0.10} & 18.6 & \textbf{0.94} & 1.39 & \textbf{0.07} & 7.91 & \textbf{0.33} & 1.46 & \textbf{0.06} & 9.20 & \textbf{0.75} \\
\quad InnerCity3 & 1.3 & 1.53 & \textbf{0.12} & 10.0 & \textbf{0.25} & 1.11 & \textbf{0.11} & 7.31 & \textbf{0.24} & 1.44 & \textbf{0.15} & 9.22 & \textbf{1.15} & 1.55 & \textbf{0.12} & 10.4 & \textbf{0.16} \\
\quad Marketplace1 & 1.1 & 0.23 & \textbf{0.08} & 2.09 & \textbf{0.51} & 0.70 & \textbf{0.15} & 2.14 & \textbf{0.30} & 0.31 & \textbf{0.08} & 2.22 & \textbf{0.32} & 0.21 & \textbf{0.18} & 1.78 & \textbf{0.37} \\
\quad Marketplace2 & 1.0 & 0.22 & \textbf{0.07} & 1.68 & \textbf{0.30} & 0.55 & \textbf{0.16} & 1.12 & \textbf{0.50} & 0.22 & \textbf{0.08} & 1.74 & \textbf{0.38} & 0.20 & \textbf{0.12} & 1.66 & \textbf{0.29} \\
\quad Marketplace3 & 0.9 & 0.23 & \textbf{0.04} & 1.73 & \textbf{0.34} & 0.60 & \textbf{0.21} & 1.20 & \textbf{0.51} & 0.34 & \textbf{0.14} & 1.88 & \textbf{0.19} & 0.24 & \textbf{0.08} & 1.79 & \textbf{0.18} \\
\quad ParkingGarage1 & 0.6 & 0.07 & \textbf{0.09} & 0.39 & \textbf{0.38} & 0.07 & \textbf{0.06} & 0.41 & \textbf{0.33} & 0.09 & \textbf{0.08} & 0.37 & \textbf{0.33} & 0.08 & \textbf{0.07} & 0.46 & \textbf{0.33} \\
\quad ParkingGarage2 & 0.6 & 0.07 & \textbf{0.09} & 0.09 & \textbf{0.13} & 0.08 & \textbf{0.08} & 0.10 & \textbf{0.11} & 0.08 & \textbf{0.10} & 0.14 & \textbf{0.14} & 0.07 & \textbf{0.09} & 0.13 & \textbf{0.12} \\
\quad ParkingGarage3 & 0.6 & 0.06 & \textbf{0.09} & 0.27 & \textbf{0.31} & 0.06 & \textbf{0.08} & 0.29 & \textbf{0.35} & 0.06 & \textbf{0.10} & 0.36 & \textbf{0.37} & 0.06 & \textbf{0.08} & 0.21 & \textbf{0.34} \\
\quad Suburb1 & 4.5 & 9.62 & \textbf{0.07} & 156 & \textbf{0.27} & 5.89 & \textbf{0.13} & 96.1 & \textbf{1.07} & 10.9 & \textbf{0.14} & 186 & \textbf{0.51} & 10.8 & \textbf{0.10} & 200 & \textbf{1.78} \\
\quad Suburb2 & 4.6 & 10.2 & \textbf{0.10} & 157 & \textbf{0.46} & 6.23 & \textbf{0.18} & 99.9 & \textbf{0.48} & 11.7 & \textbf{0.13} & 186 & \textbf{1.33} & 12.2 & \textbf{0.13} & 209 & \textbf{1.63} \\
\quad Suburb3 & 4.8 & 11.6 & \textbf{0.08} & 180 & \textbf{1.07} & 6.55 & \textbf{0.16} & 108 & \textbf{0.40} & 12.7 & \textbf{0.12} & 191 & \textbf{1.68} & 12.8 & \textbf{0.11} & 216 & \textbf{1.64} \\
\quad Theater1 & 2.5 & 7.34 & \textbf{0.18} & 43.1 & \textbf{1.85} & 1.08 & \textbf{0.13} & 3.24 & \textbf{0.50} & 8.24 & \textbf{0.28} & 43.4 & \textbf{1.28} & 9.18 & \textbf{0.24} & 50.3 & \textbf{1.50} \\
\quad Theater2 & 2.7 & 9.35 & \textbf{0.20} & 48.7 & \textbf{0.92} & 2.13 & \textbf{0.12} & 23.4 & \textbf{0.41} & 10.6 & \textbf{0.31} & 49.4 & \textbf{1.63} & 11.5 & \textbf{0.25} & 55.7 & \textbf{0.35} \\
\quad Theater3 & 2.5 & 7.60 & \textbf{0.23} & 40.7 & \textbf{0.95} & 2.39 & \textbf{0.23} & 11.5 & \textbf{2.29} & 8.03 & \textbf{0.23} & 43.0 & \textbf{4.03} & 8.63 & \textbf{0.13} & 48.7 & \textbf{2.22} \\
\quad UndergroundCarPark1 & 0.3 & 0.07 & \textbf{0.05} & 0.35 & \textbf{0.20} & 0.06 & \textbf{0.04} & 0.30 & \textbf{0.13} & 0.05 & \textbf{0.04} & 0.29 & \textbf{0.16} & 0.06 & \textbf{0.04} & 0.28 & \textbf{0.11} \\
\quad UndergroundCarPark2 & 0.3 & 0.08 & \textbf{0.07} & 0.34 & \textbf{0.20} & 0.07 & \textbf{0.05} & 0.39 & \textbf{0.15} & 0.05 & \textbf{0.06} & 0.25 & \textbf{0.15} & 0.07 & \textbf{0.04} & 0.25 & \textbf{0.09} \\
\quad UndergroundCarPark3 & 0.3 & 0.05 & \textbf{0.03} & 0.29 & \textbf{0.13} & 0.03 & \textbf{0.03} & 0.28 & \textbf{0.07} & 0.02 & \textbf{0.03} & 0.13 & \textbf{0.08} & 0.04 & \textbf{0.05} & 0.18 & \textbf{0.05} \\
\quad CountryRoad1$^\dagger$ & 8.8 & 12.4 & \textbf{1.01} & 86.5 & \textbf{0.89} & 4.84 & \textbf{1.47} & 40.9 & \textbf{2.15} & 16.6 & \textbf{0.59} & 133 & \textbf{0.81} & 19.7 & \textbf{0.26} & 151 & \textbf{0.62} \\
\multicolumn{18}{@{}l}{\emph{MulRan}} \\
\quad DCC01 & 4.9 & 6.99 & \textbf{0.98} & 19.8 & \textbf{1.52} & 23.7 & \textbf{4.68} & 56.1 & \textbf{8.75} & 5.95 & \textbf{0.39} & 16.0 & \textbf{1.82} & 4.73 & \textbf{0.30} & 13.1 & \textbf{1.94} \\
\quad DCC02 & 4.3 & 4.75 & \textbf{0.44} & 16.4 & \textbf{1.44} & 19.3 & \textbf{1.83} & 45.2 & \textbf{2.79} & 3.54 & \textbf{0.72} & 13.8 & \textbf{1.68} & 3.64 & \textbf{0.31} & 10.7 & \textbf{1.45} \\
\quad DCC03 & 5.4 & 6.56 & \textbf{0.83} & 16.7 & \textbf{2.87} & 16.1 & \textbf{1.08} & 39.3 & \textbf{1.60} & 3.50 & \textbf{1.22} & 10.5 & \textbf{1.73} & 3.75 & \textbf{0.46} & 10.6 & \textbf{1.93} \\
\quad KAIST01 & 6.1 & 6.12 & \textbf{1.49} & 15.0 & \textbf{2.38} & 25.2 & \textbf{1.86} & 61.0 & \textbf{2.92} & 4.70 & \textbf{0.96} & 13.5 & \textbf{1.63} & 5.81 & \textbf{1.15} & 13.8 & \textbf{1.93} \\
\quad KAIST02 & 6.0 & 5.50 & \textbf{1.92} & 16.6 & \textbf{2.71} & 25.9 & \textbf{1.97} & 65.0 & \textbf{3.65} & 4.57 & \textbf{0.92} & 14.2 & \textbf{1.61} & 4.42 & \textbf{1.03} & 12.3 & \textbf{1.68} \\
\quad KAIST03 & 6.3 & 6.78 & \textbf{1.46} & 18.1 & \textbf{2.17} & 29.3 & \textbf{1.88} & 65.9 & \textbf{3.34} & 5.38 & \textbf{1.08} & 14.9 & \textbf{2.00} & 5.10 & \textbf{1.00} & 12.9 & \textbf{1.51} \\
\quad Riverside02 & 6.6 & 29.4 & \textbf{1.67} & 62.0 & \textbf{3.38} & 69.7 & \textbf{6.10} & 162 & \textbf{13.2} & 11.1 & \textbf{1.06} & 25.6 & \textbf{1.34} & 20.0 & \textbf{1.53} & 39.7 & \textbf{2.98} \\
\quad Riverside03 & 7.2 & 14.6 & \textbf{1.48} & 23.3 & \textbf{3.35} & 49.7 & \textbf{2.81} & 103 & \textbf{6.45} & 7.73 & \textbf{2.79} & 15.4 & \textbf{6.55} & 10.0 & \textbf{3.20} & 19.8 & \textbf{8.14} \\
\quad Riverside01$^\dagger$ & 6.4 & 20.0 & \textbf{2.32} & 89.1 & \textbf{4.71} & 66.5 & \textbf{4.55} & 164 & \textbf{7.96} & 8.37 & \textbf{1.56} & 47.9 & \textbf{2.09} & 14.5 & \textbf{1.33} & 54.4 & \textbf{2.13} \\
\multicolumn{18}{@{}l}{\emph{Boreas-RT}} \\
\quad 2024-12-04-11-45 & 11.1 & 13.8 & \textbf{1.89} & 86.9 & \textbf{2.74} & 11.4 & \textbf{3.96} & 20.6 & \textbf{6.24} & 18.1 & \textbf{1.53} & 154 & \textbf{3.65} & 13.8 & \textbf{2.33} & 131 & \textbf{4.05} \\
\quad 2025-08-06-07-05 & 8.6 & 5.74 & \textbf{0.73} & 45.6 & \textbf{2.16} & 10.9 & \textbf{1.36} & 27.6 & \textbf{1.89} & 5.63 & \textbf{0.72} & 41.1 & \textbf{2.09} & 5.69 & \textbf{0.73} & 46.1 & \textbf{2.11} \\
\quad 2024-12-03-13-13$^\dagger$ & 9.5 & 14.0 & \textbf{0.56} & 163 & \textbf{3.20} & 4.48 & \textbf{0.65} & 33.4 & \textbf{0.73} & 16.3 & \textbf{0.48} & 187 & \textbf{2.04} & 15.7 & \textbf{0.46} & 175 & \textbf{1.67} \\
\multicolumn{18}{@{}l}{\emph{NTU4DRadLM}} \\
\quad loop3 & 4.2 & 11.3 & \textbf{2.45} & 18.5 & \textbf{2.76} & 20.3 & \textbf{2.19} & 33.8 & \textbf{2.59} & 9.99 & \textbf{2.69} & 16.0 & \textbf{5.85} & 8.64 & \textbf{2.10} & 13.0 & \textbf{2.37} \\
\quad loop2$^\dagger$ & 4.8 & 12.6 & \textbf{2.82} & 44.2 & \textbf{3.42} & 61.3 & \textbf{6.26} & 117 & \textbf{9.42} & 11.0 & \textbf{3.21} & 30.5 & \textbf{4.55} & 7.00 & \textbf{3.60} & 39.8 & \textbf{4.42} \\
\bottomrule
\end{tabular}
}
\end{table*}

\emph{FAST-LIO2.}
Table~\ref{tab:summary} summarises the results, Table~\ref{tab:drives} lists every drive.
The layer reduces the accumulated height error from \flAcO{} to \flAcC\,m on average, and the aligned error from \flAlO{} to \flAlC\,m.
On \flNOne{} of the \flN{} drives the accumulated error stays below 1\,m, and on none does it exceed \flEMax\,m.
The gain is largest where it matters most, on long and fast drives: on the five country-road and highway drives of 9 to 12\,km, the mean falls from \longO{} to \longC\,m.
Expressed as a slope, the height error at the end of the \flSlN{} drives longer than 4\,km corresponds to $\flSlMed\dgr$ in the median and to $\flSlMax\dgr$ at most.
No drive is made noticeably worse.
The only increases, by at most \flWorseMax\,m, occur in parking garages, where the original error is below 0.3\,m and the drive is over before the layer has anything to correct.

Fig.~\ref{fig:profiles} shows where the improvement comes from.
As expected from Sec.~\ref{sec:tilt}, the error of the original odometry depends on the route.
On Highway2, which leads in one general direction, the error grows ever faster, because the tilt itself is growing.
On Riverside02 and on the Boreas-RT drive, which turn back, it swings with the direction of travel, and near the end of the latter it even passes through zero, although the trajectory is anything but level.
With the layer, the error no longer grows with the distance but stays within a few metres of zero, on the route that leads away from its start as well as on those that turn back.

\emph{Other systems.}
The layer is not tied to a particular estimator.
KISS-ICP and GenZ-ICP, which have no access to gravity, start from larger errors than FAST-LIO2 and end at a similar level, \kiAcC{} and \gzAcC\,m.
LIO-SAM contains a correction that resembles ours: at every scan it moves its roll and pitch by 1\,\% towards the attitude that comes with the IMU data, here from a Mahony filter \cite{mahony2008complementary}.
It nevertheless accumulates \lsAcO\,m.
The filter does not know the acceleration of the vehicle, and what the correction gains, the registration to the tilted map takes back.
With the layer, the error falls to \lsAcC\,m.
LIO-SAM also shows that a constant is not enough: with the elevation correction alone, its accumulated error grows on \lsDelW{} of the \lsDelN{} drives with a spinning LiDAR, on 2024-12-04-11-45 for example from \lsDelO{} to \lsDelD\,m; with the layer it falls to \lsDelC\,m.

The mean of LIO-SAM is dominated by a single drive.
On Highway3 its attitude tilts by about one degree between the tenth and the thirtieth second, before the layer can tell such a jump from an error of the vertical at the start, and \lsHwThreeC\,m remain; without this drive the mean is \lsRestC\,m.
KISS-ICP has its largest error on the same drive, \kiHwThreeC\,m, after its attitude has changed by $\winKiss\dgr$ within the first second.
Among all test drives of the four systems, a single one becomes clearly worse, ParkingGarage3 with GenZ-ICP (\gzGarO{} to \gzGarC\,m), where the error was small to begin with.

\emph{Horizontal error.}
The layer changes neither the heading nor the motion between scans, and the horizontal error shows it: relative to the odometry with the elevation correction alone, it changes by at most \hChange\,\% in the geometric mean for each of the four systems.
On a single drive it grows by more than 10\,\%, again Highway3 with LIO-SAM (\lsHwThreeHD{} to \lsHwThreeHC\,m).
There, the tilted trajectory of the odometry is foreshortened by \hwThreeShort\,m in the horizontal plane, which happens to hide part of its own error; the levelled trajectory has the correct length, and the error appears in full.
The elevation correction itself does act on the horizontal error, because it acts on the registration.
It lowers the mean for FAST-LIO2 (\flHoO{} to \flHoD\,m) and GenZ-ICP (\gzHoO{} to \gzHoD\,m), leaves it nearly unchanged for LIO-SAM (\lsHoO{} to \lsHoD\,m), and raises it for KISS-ICP (\kiHoO{} to \kiHoD\,m).
For the two LiDAR-only systems, nearly all of this change comes from the three highway drives.

\subsection{Short and long distances}
\label{sec:segments}

\begin{figure}[t]
\centering
\includegraphics[width=\columnwidth]{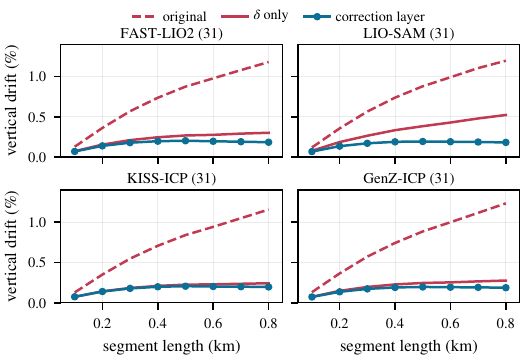}
\caption{Vertical drift over road segments of different length, in per cent of the length; mean over the test drives that contain segments of all lengths (number in brackets).}
\label{fig:segments}
\end{figure}

Both height errors are dominated by the long distances.
Fig.~\ref{fig:segments} separates the scales with the relative error of the KITTI benchmark \cite{geiger2012kitti}: every segment of a given length is aligned at its beginning, and the vertical error at its end is divided by the length.

Over 100\,m, the layer changes almost nothing.
FAST-LIO2 with the elevation correction drifts by \flSegDS\,\% with and without it, as intended for a reference with a time constant of ten seconds: the short-term accuracy is that of the odometry.
With growing length the curves separate.
The relative error of the original odometry keeps growing, to \flSegOL\,\% at 800\,m for FAST-LIO2, the signature of a pitch that drifts systematically.
The elevation correction removes most of this growth, but not all of it, and least of all for LIO-SAM (\lsSegDL\,\%).
With the layer, the curves level off or fall beyond 400\,m, and at 800\,m all four systems are below \segMaxC\,\%.
The layer does not make the odometry more precise; it keeps its errors from adding up.

\subsection{What each part contributes}
\label{sec:ablation}

\begin{table*}[t]
\centering
\caption{Contribution of the parts of the layer, FAST-LIO2: mean aligned and accumulated height error (\textup{m}) over the test drives. Top: the layer is built up step by step. Middle: one detail of the complete layer is replaced. Bottom: what cannot be left out. On NTU4DRadLM, $\delta = 0$}
\label{tab:ablation}
\fittext{\begin{tabular}{@{}lrrrrrrrrrr@{}}
\toprule
& \multicolumn{2}{c}{Odyssey} & \multicolumn{2}{c}{MulRan} & \multicolumn{2}{c}{Boreas-RT} & \multicolumn{2}{c}{NTU4DRadLM} & \multicolumn{2}{c}{all drives} \\
\cmidrule(lr){2-3}\cmidrule(lr){4-5}\cmidrule(lr){6-7}\cmidrule(lr){8-9}\cmidrule(lr){10-11}
Configuration & align. & acc. & align. & acc. & align. & acc. & align. & acc. & align. & acc. \\
\midrule
original odometry & 11.5 & 103 & 10.1 & 23.5 & 9.80 & 66.2 & 11.3 & 18.5 & 11.1 & 81.4 \\
elevation correction $\delta$ only & 2.53 & 16.5 & 4.00 & 7.72 & 2.74 & 13.8 & 11.3 & 18.5 & 3.10 & 14.5 \\
$\delta$ + gravity anchor & 0.42 & 3.54 & 11.4 & 23.2 & 1.89 & 6.75 & 17.4 & 37.9 & 3.33 & 8.90 \\
\quad + accelerometer offset & 0.42 & 2.94 & 1.45 & 3.90 & 2.09 & 7.00 & 2.54 & 8.04 & 0.79 & 3.50 \\
\quad + vertical at the start & 0.42 & 2.28 & 1.28 & 2.48 & 2.10 & 4.56 & 2.45 & 2.76 & 0.75 & 2.46 \\
\quad + gyroscope (complete layer) & \textbf{0.21} & \textbf{0.88} & \textbf{1.28} & \textbf{2.48} & \textbf{1.31} & \textbf{2.45} & \textbf{2.45} & \textbf{2.76} & \textbf{0.56} & \textbf{1.36} \\
\midrule
uniform instead of matched weights & 0.21 & 1.11 & 1.28 & 2.45 & 1.89 & 3.26 & 2.45 & 2.76 & 0.59 & 1.56 \\
same wide prior $\sigma_b$ for all IMUs & 0.20 & 1.38 & 1.29 & 2.49 & 1.30 & 2.33 & 2.31 & 2.56 & 0.55 & 1.70 \\
vertical at the start taken as exact & 0.21 & 1.00 & 1.45 & 3.90 & 1.24 & 4.08 & 2.54 & 8.04 & 0.60 & 1.99 \\
\midrule
complete layer without $\delta$ & 0.47 & 3.72 & 14.1 & 30.2 & 2.83 & 6.02 & 2.45 & 2.76 & 3.60 & 9.54 \\
anchor without the odometry velocity & 3.51 & 17.8 & 18.1 & 35.4 & 16.3 & 51.5 & 2.68 & 13.2 & 7.33 & 23.3 \\
Mahony attitude filter & 5.84 & 37.3 & 16.3 & 42.0 & 35.9 & 83.8 & 2.92 & 4.50 & 9.64 & 39.9 \\
\bottomrule
\end{tabular}
}
\end{table*}

\emph{Building up the layer.}
Table~\ref{tab:ablation} builds the layer up step by step.
Removing the systematic drift with $\delta$ lowers the accumulated error from \flAcO{} to \abDeltaAc\,m, but a tilt remains that grows with the distance.
Adding the anchor alone helps with good accelerometers and fails with poor ones.
With the MTi-300 and the Livox sensor, whose offsets correspond to tilts of half a degree and one degree, the trajectory is levelled to a wrong vertical and ends no better than the original odometry (\flAnchorMr{} against \flOrigMr\,m on MulRan) or worse (\flAnchorNtu{} against \flOrigNtu\,m on NTU4DRadLM).
A gravity reference that ignores its own errors is thus worth little with the sensors most vehicles carry.
Estimating the offset repairs this, and estimating the error of the vertical at the start brings the two datasets to \flStartMr{} and \flStartNtu\,m.
With the two low-noise gyroscopes the remaining error is mostly lag, and the blend reduces it from \flStartOdy{} to \flFullOdy\,m on Odyssey and from \flStartBor{} to \flFullBor\,m on Boreas-RT.
The size of this effect agrees with the analysis of the lag: with the drift rates of the three highway drives, measured against gravity, \eqref{eq:lag} predicts that the gyroscope lowers the final height by \lagPreLo{} to \lagPreHi\,m; the observed change is \lagObsLo{} to \lagObsHi\,m.

\emph{Details of the reference.}
The middle part of the table replaces one detail at a time.
Uniform instead of matched weights raise the mean accumulated error from \flAcC{} to \abBoxAc\,m, a common wide prior for all accelerometers to \abWideAc\,m, and a vertical at the start that is taken as exact to \abExactAc\,m.
The effects fall where they are expected: the prior matters for the M300, whose offset is small and would otherwise be overestimated, and the start vertical for the other sensors, whose larger offset corrupts the very first window.
With LIO-SAM only the prior makes a difference (\lsabWide{} instead of \lsAcC\,m); the other two details change its mean by less than 0.1\,m.

\emph{What cannot be left out.}
Without the elevation correction, the tilt of the odometry on MulRan grows faster than an anchor with a time constant of ten seconds can follow, and the layer makes the result worse than the original (\flNoDeltaMr\,m).
The exact value of $\delta$, on the other hand, is not critical once the anchor is there.
If it is calibrated on another drive, Theater1 instead of CountryRoad1, it changes by $0.003\dgr$ for KISS-ICP and by $0.010\dgr$ for GenZ-ICP.
On the other Odyssey drives, the accumulated error of the odometry alone reacts strongly, from \rbkiDB{} to \rbkiDA\,m and from \rbgzDB{} to \rbgzDA\,m, that of the corrected trajectory hardly, from \rbkiCB{} to \rbkiCA\,m and from \rbgzCB{} to \rbgzCA\,m.

Without the velocity of the odometry, the anchor levels the trajectory to the direction of the total specific force, and the error rises to \abNoVelAc\,m.
A conventional attitude filter \cite{mahony2008complementary}, which has no velocity either and relies on the gyroscope to average over the vehicle acceleration, ends at \abMahonyAc\,m even with the best of four gain settings; the accelerations of a road vehicle last too long to be averaged out.

\subsection{Are the estimated errors the true ones?}
\label{sec:offsets}

\begin{figure*}[t]
\centering
\includegraphics[width=\textwidth]{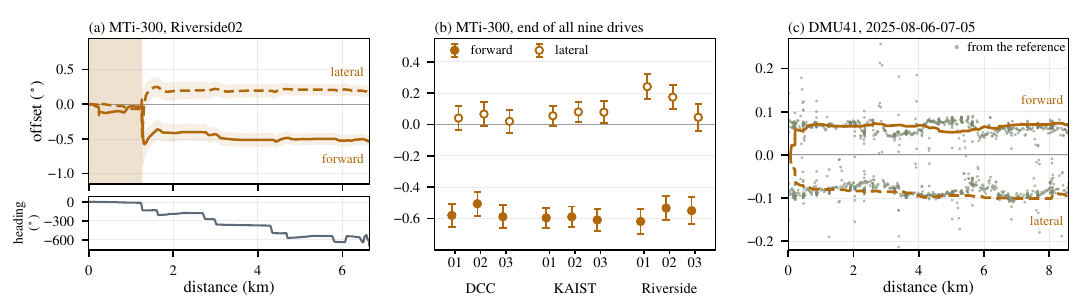}
\caption{Accelerometer offset estimated online, expressed as a tilt. (a) One MulRan drive, with one standard deviation, and the heading below. For 1.3\,km the road is straight and the offset remains unknown; the first turn reveals it. (b) Estimate at the end of all nine MulRan drives, with one standard deviation; each drive starts from zero. (c) Boreas-RT, with the offset computed for single windows from the reference trajectory.}
\label{fig:offset}
\end{figure*}

A filter that reduces the height error might do so for the wrong reason, by using the offset as a free parameter.
Fig.~\ref{fig:offset} speaks against this.
On Riverside02 the vehicle first drives straight ahead for 1.3\,km.
As Sec.~\ref{sec:errors} predicts, the offset cannot be determined during this time: the estimate stays near zero, and its standard deviation only falls from \sbMr{} to $\ofOneSdA\dgr$.
The first turn brings the standard deviation down to $\ofOneSdB\dgr$ within 150\,m and the estimate to within $\ofOneDev\dgr$ of its final value, where it stays over the remaining five kilometres.

The estimates are also repeatable.
On the nine MulRan drives, recorded on six days between June and September 2019 and each started without any knowledge of the offset, the forward component ends between $-\ofMrLo$ and $-\ofMrHi\dgr$, with a standard deviation of only $\ofMrSd\dgr$ (Fig.~\ref{fig:offset}b).
The lateral component is smaller and scatters a little more ($\ofMrLatSd\dgr$), as much as the filter itself states ($\ofMrSig\dgr$).
Where the reference trajectory has an accurate attitude, the offset can be computed independently by inserting the reference into~\eqref{eq:gravity} (Fig.~\ref{fig:offset}c).
On Boreas-RT, where this gives an offset of $\ofBorRms\dgr$ (RMS over the two components of the three drives), the estimate at the end of a drive agrees with it to $\ofBorErr\dgr$.
On Odyssey the offset itself is only $\ofOdyRms\dgr$, close to what can be measured in this way at all; the estimate remains within the same bound, so that the filter does not invent an offset where there is none.

These numbers also explain what is left.
An offset that is wrong by $\ofMrSd\dgr$, the scatter on MulRan, costs \ofMrCost\,m of height per kilometre, which over the six kilometres of a typical drive is the size of the remaining error (\flFullMr\,m).
With the better accelerometers of Odyssey and Boreas-RT, the vertical is known to about two hundredths of a degree, and a few metres after 12\,km are what this accuracy allows.

\subsection{Which gyroscope helps}
\label{sec:whichgyro}

\begin{table}[t]
\centering
\caption{Mean accumulated height error (\textup{m}) without and with the gyroscope. Bold: the setting that follows from the limit of 0.3\,\arw{} on the angular random walk (ARW)}
\label{tab:gyro}
\fitcol{\begin{tabular}{@{}lrrrrrrrrr@{}}
\toprule
& & \multicolumn{2}{c}{FAST-LIO2} & \multicolumn{2}{c}{LIO-SAM} & \multicolumn{2}{c}{KISS-ICP} & \multicolumn{2}{c}{GenZ-ICP} \\
\cmidrule(lr){3-4}\cmidrule(lr){5-6}\cmidrule(lr){7-8}\cmidrule(lr){9-10}
IMU & ARW & off & on & off & on & off & on & off & on \\
\midrule
iNAT-M300 & 0.07 & 2.28 & \textbf{0.88} & 5.22 & \textbf{2.28} & 1.77 & \textbf{2.23} & 3.29 & \textbf{1.53} \\
DMU41 & 0.16 & 4.56 & \textbf{2.45} & 7.79 & \textbf{4.06} & 2.49 & \textbf{2.87} & 4.42 & \textbf{3.08} \\
MTi-300 & 0.62 & \textbf{2.48} & 5.14 & \textbf{5.34} & 5.51 & \textbf{2.30} & 5.79 & \textbf{2.69} & 6.28 \\
Livox & 0.76 & \textbf{2.76} & 5.21 & \textbf{2.59} & 9.18 & \textbf{5.85} & 3.32 & \textbf{2.37} & 7.12 \\
\bottomrule
\end{tabular}
}
\end{table}

Table~\ref{tab:gyro} switches the gyroscope on and off for every sensor and every odometry.
With the two low-noise sensors, it more than halves the error of FAST-LIO2, LIO-SAM and GenZ-ICP on Odyssey and lowers it on Boreas-RT.
With the two others it makes the result worse in all cases but one, in most of them by a factor of about two or more.
The limit on the angular random walk sorts the sensors accordingly, and since it is measured at standstill, it can be checked before the first drive.
It is a rule of thumb drawn from four sensors: the noise at standstill says nothing about errors that appear only in motion.

KISS-ICP is an exception in two respects.
Even with the low-noise sensors the gyroscope makes it slightly worse (\gykiOff{} to \gykiOn\,m on Odyssey).
A likely reason is that without the gyroscope its error is already the smallest of the four, so that there is little left to gain, while the weight~\eqref{eq:weight} assumes the same drift for every odometry.
Conversely, the noisier gyroscope of NTU4DRadLM improves it (\gykiNtuOff{} to \gykiNtuOn\,m), although on a single test drive.
We keep one rule for all systems.

\subsection{Window length and time constant}
\label{sec:sens}

\begin{figure}[t]
\centering
\includegraphics[width=\columnwidth]{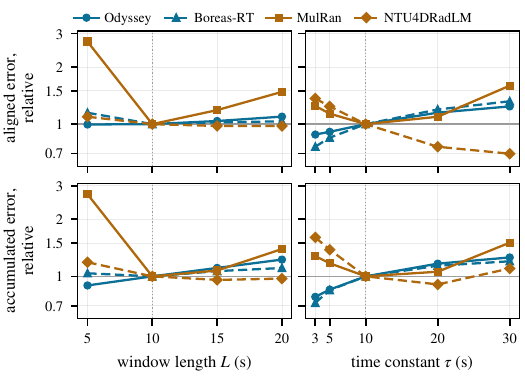}
\caption{Height error of FAST-LIO2 with the correction layer for other window lengths $L$ and time constants $\tau$, relative to the error with 10\,s (geometric mean over the test drives of each dataset). Teal: datasets with a low-noise IMU, brown: the two others.}
\label{fig:sens}
\end{figure}

The length of the window trades noise against delay.
In~\eqref{eq:gravity}, an error of the velocity is divided by $L$, so that a short window is noisy, while a long one reports a tilt that is no longer current.
Fig.~\ref{fig:sens} shows that 10\,s is a sound compromise.
With 5\,s the error on MulRan is \senLFiveMrAc{} times as large: on all eight test drives the estimated forward offset shifts in the same direction, by $\ofLFive\dgr$ on average, presumably because systematic errors of the velocity weigh twice as much in a window of half the length.
With 20\,s the error grows by up to \senLTwentyMax\,\%.

The best time constant depends on the sensor.
According to~\eqref{eq:lag}, a faster anchor lags less, but it also passes more of the noise of the reference to the output.
With the two low-noise IMUs the lag dominates, and an anchor of 3 to 5\,s would lower the error by a further \tauGainLo{} to \tauGainHi\,\%; with the other two the noise dominates, and it raises the error by \tauLossLo{} to \tauLossHi\,\%.
We keep 10\,s for all sensors as a compromise.

\section{Discussion}
\label{sec:discussion}

\emph{Where the layer fits.}
The layer needs nothing but the poses of an odometry and the raw IMU data.
It can be added to a running system, to closed software, or to trajectories recorded earlier.
Because nothing is fed back, the map inside the odometry stays tilted; a map for further use has to be assembled from the corrected poses.
This is the price for leaving the estimator untouched, and the reason why the correction works: inside, it would have to fight the registration.

\emph{What sets the limit.}
What remains on long drives is close to what the accelerometer allows.
An error of a few hundredths of a degree in the vertical amounts to several metres of height after 12\,km, and no processing of the same data removes it.
Going further requires information of another kind, such as revisited places, a map, or an occasional satellite height.

\emph{What the layer cannot observe.}
It does not correct horizontal errors.
The first pose of the odometry defines the vertical at the start, and a jump of the attitude within the first half minute is not fully recovered, as Highway3 shows with two of the systems; starting from standstill, with the vertical measured before the odometry moves, would avoid it.
The layer also depends on the velocity of the odometry: where the scans no longer constrain the motion, as in long tunnels, the velocity is wrong and so is the direction of gravity.
Finally, over the first few hundred metres its output is that of the odometry, so that short drives gain little.

\emph{Validity.}
The layer was designed with the datasets used here.
Its parameters were not adapted to individual drives or odometry systems, but two of the datasets contribute only one or two test drives, and a test on data recorded after the design was fixed remains to be done.

\section{Conclusion}
\label{sec:conclusion}
Height drift of LiDAR-inertial odometry is a tilt that the map preserves and that a tightly coupled IMU cannot reveal, because the estimator can explain it as an accelerometer bias.
LEVEL removes the systematic part of this tilt with a constant.
This paper extended it to the use of an IMU: gravity calibrates the constant without a reference trajectory, and restoring the direction of gravity outside the estimator removes most of what the constant leaves.
The layer owes its accuracy to the treatment of the errors of its own reference: a gravity measurement in which velocity and specific force cover the same time, online estimates of the accelerometer offset and of the vertical at the start, which become observable when the vehicle turns, and a gyroscope that reduces the lag.
On \nTest{} drives it reduced the accumulated height error of FAST-LIO2 from \flAcO{} to \flAcC\,m, and that of three other systems by factors of \minF{} to \maxF, while the short-term accuracy and the heading remained those of the odometry.
The remaining error is set by the accelerometer; a natural next step is to combine the layer with revisited places or an occasional external height.

\end{document}